\documentclass[10pt,twocolumn,letterpaper]{article}
\usepackage[pagenumbers]{cvpr}
\newcommand{\papertitle}{MASTER: Medical Annotation Skills Transferred from Expert Recordings}
\usepackage{tikz} %
\usepackage{algorithm}
\usepackage[noend]{algpseudocode}

\definecolor{cvprblue}{rgb}{0.21,0.49,0.74}
\usepackage[pagebackref,breaklinks,colorlinks,allcolors=cvprblue]{hyperref}
\def\confName{CVPR}
\def\confYear{2027}

\usepackage[most]{tcolorbox}
\newcounter{promptbox}
\renewcommand{\thepromptbox}{S\arabic{promptbox}}
\newcounter{skillbox}
\renewcommand{\theskillbox}{S\arabic{skillbox}}
\AtEndPreamble{\crefname{promptbox}{Prompt}{Prompts}\Crefname{promptbox}{Prompt}{Prompts}%
    \crefname{skillbox}{Listing}{Listings}\Crefname{skillbox}{Listing}{Listings}}
\tcbset{suppbox/.style={breakable, enhanced jigsaw, colback=gray!4, colframe=gray!60,
    boxrule=0.5pt, arc=1pt, left=4pt, right=4pt, top=3pt, bottom=3pt,
    fonttitle=\small\bfseries, halign title=flush left, coltitle=black, colbacktitle=gray!18, fontupper=\footnotesize\ttfamily\raggedright}}
\newtcolorbox{promptbox}[2]{suppbox, title={\refstepcounter{promptbox}\label{#1}Prompt~\thepromptbox: #2}}
\newtcolorbox{skillbox}[2]{suppbox, title={\refstepcounter{skillbox}\label{#1}Listing~\theskillbox: #2}}
\lstdefinestyle{skill}{basicstyle=\footnotesize\ttfamily, columns=fullflexible, keepspaces=true,
    moredelim=[is][\color{cvprblue}]{@@}{@@}, moredelim=[is][\color{gray}]{!!}{!!},
    moredelim=[l][\bfseries]{\#\#},%
    aboveskip=0pt, belowskip=0pt, breaklines=true, breakatwhitespace=true, breakindent=2em, showstringspaces=false, upquote=false, literate={"}{{\char34}}1}
\newtcblisting{skilllisting}[3][]{suppbox, unbreakable, listing only, listing options={style=skill},
    title after break={Listing~\theskillbox\ (continued)},
    title={\refstepcounter{skillbox}\label{#2}Listing~\theskillbox: #3}, #1}

\newtcolorbox{promptboxwide}[2]{suppbox, unbreakable, fontupper=\scriptsize\ttfamily\raggedright, title={\refstepcounter{promptbox}\label{#1}Prompt~\thepromptbox: #2}}
\newtcolorbox{promptboxflow}[2]{suppbox, fontupper=\footnotesize\ttfamily\raggedright, before skip=6pt, after skip=8pt,
    title={\refstepcounter{promptbox}\label{#1}Prompt~\thepromptbox: #2}}

\usepackage{placeins}
\usepackage{array}
\newcolumntype{L}[1]{>{\raggedright\arraybackslash}p{#1}}

\title{\papertitle}
\author{
Xinliu Zhong$^{1*}$ \quad Jialu Liu$^{1*}$ \quad Ruiying Liu$^{1}$ \quad Yue Yu$^{1,2}$ \quad Yifei Wang$^{3}$\\
Nikolay Y. Yordanov$^{4}$ \quad Adam E. Goldman-Yassen$^{1}$ \quad Chuan Huang$^{1}$ \quad Yun Wang$^{1}$\\\\[0.6em]
{\normalsize $^{1}$Emory University \quad $^{2}$University of Toronto \quad $^{3}$Georgia Institute of Technology}\\
{\normalsize $^{4}$Multiprofile Hospital for Active Treatment in Neurology and Psychiatry ``St.~Naum''}
}

\begin{document}
\maketitle
\begin{abstract}
Existing medical segmentation agents primarily orchestrate pretrained interactive segmentation models, but fail to capture experts' procedural annotation knowledge and transfer it to unseen subjects and segmentation tasks.
To address these limitations, we present \emph{MASTER}, an agentic framework that learns executable segmentation skills from expert recordings and transfers them to unseen segmentation tasks. 
By extracting reusable software-operation skills and target-specific annotation knowledge from demonstrations, \emph{MASTER} enables an execution agent to autonomously annotate, inspect, and refine 3D segmentations in annotation software. Given a single demonstration and its reference annotation of an unseen target, \emph{MASTER} adapts its learned skills through demonstration-guided reflection and execution feedback, without task-specific model retraining.
Experiments across seven anatomical and pathological segmentation tasks spanning multiple MRI sequences and CT demonstrate its effectiveness and generalizability. \emph{MASTER} achieves a mean Dice of \textbf{0.799}, \textbf{0.143} higher than the strongest promptable segmentation model and \textbf{0.286} higher than the strongest skill-building method. Its skills also transfer between frontier AI models. These results highlight the potential of transferring expert annotation procedures, toward adaptable medical image segmentation.
\end{abstract}

\section{Introduction}
\label{sec:intro}
\begin{figure}[t]
    \centering
    \includegraphics[width=\columnwidth]{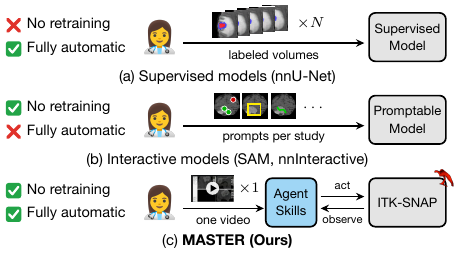}
    \caption{\textbf{Segmentation paradigms for a new target or annotation protocol.}
    (a) Supervised models require labeled volumes for retraining.
    (b) Interactive models require expert prompts on every study.
    (c) \emph{MASTER} adapts its skills from one demonstration video and operates
    ITK-SNAP on its own.}
    \label{fig:concept}
\end{figure}

Medical image segmentation is fundamental to quantitative image analysis, disease assessment, and treatment planning. Conventional supervised methods, such as nnU-Net~\cite{isensee2021nnu}, require task-specific training on expert manual annotations (\cref{fig:concept}a), whose acquisition is labor-intensive and costly. Moreover, annotation protocols are not universally standardized even for the same anatomical structure, with differences in tissue inclusion criteria and boundary definitions~\cite{geuze2005mr,yushkevich2015quantitative}. More recently, promptable segmentation models, including SAM~\cite{kirillov2023segment} and nnInteractive~\cite{isensee2025nninteractive}, have combined large-scale training on annotated datasets with flexible human interactions, such as points, boxes, or scribbles. These interactions allow experts to refine predictions according to their annotation requirements, but placing prompts, assessing boundaries, and correcting masks remain the responsibility of the human annotator (\cref{fig:concept}b).
{\renewcommand{\thefootnote}{*}\footnotetext{Equal contribution.}}

Advances in multimodal large language models (MLLMs)~\cite{NEURIPS2023_5abcdf8e,chen-etal-2024-towards-injecting} have enabled AI agents to assume these responsibilities by combining image interpretation, anatomical knowledge, and instruction following~\cite{isensee2026nninteractive} with tool use~\cite{yao2022react,gupta2023visual,suris2023vipergpt,li-etal-2024-mmedagent}. 
Recent segmentation agents~\cite{zhu2025segagent,liu2026medsam,Jiang_2026_CVPR,isensee2026nninteractive} integrate these capabilities with interactive segmentation models, with agents assuming the role of human annotators in selecting spatial prompts, assessing predicted masks, and iteratively correcting errors. However, several key limitations remain. First, these agents still rely on pretrained segmentation networks to generate masks, with their actions restricted to guiding and refining model predictions. Second, although learned policies~\cite{zhu2025segagent,liu2026medsam,Jiang_2026_CVPR} or predefined skills~\cite{isensee2026nninteractive} guide their interactions, they lack an explicit mechanism for acquiring an expert's delineation conventions and for transferring them to a new target. 

To address these challenges, we propose \emph{MASTER}, an agentic framework that equips general-purpose MLLM agents with transferable medical segmentation skills learned from expert annotation recordings (\cref{fig:concept}c). Inspired by recent advances in general-purpose agents that acquire skills from demonstrations~\cite{song2026watch,bai2026demo2tutorial,huang2026work2skill,zhang2026showui} or from their own experience~\cite{NEURIPS2023_1b44b878,wang2023voyager,wang2025inducing,zhang2026agentic} and interact with software interfaces~\cite{NEURIPS2024_5d413e48}, we extend this paradigm to medical image segmentation, where successful annotation requires not only software operation but also domain-specific clinical knowledge~\cite{shen2026medopenclaw,shakeel2026medspot}.
Instead of learning image-to-mask mappings from large annotated datasets, \emph{MASTER} distills expert demonstrations into structured, executable skills containing anatomical knowledge, annotation strategies, tool operations, and iterative correction procedures. These skills enable an agent to operate annotation software such as ITK-SNAP~\cite{py06nimg} autonomously, performing segmentation while maintaining traceable records of its actions and their clinical rationale. To accommodate a new target, \emph{MASTER} further supports knowledge-guided skill adaptation, incorporating target-specific clinical knowledge from a single expert demonstration and refining the adapted skills through execution feedback. This design enables reusable annotation procedures to be applied across subjects and efficiently transferred to previously unseen segmentation targets without task-specific model retraining.

In summary, our main contributions are as follows:
\begin{itemize}
    \item \textbf{MASTER.} A demonstration-driven framework that enables agents to acquire expert annotation knowledge and perform medical image segmentation autonomously by learning from expert recordings, without training segmentation models.
    \item \textbf{Execution-verified skill induction.} We develop a skill induction stage in which the agent learns four fundamental annotation behaviors by performing expert demonstrations in ITK-SNAP, combining executable graphical user interface (GUI) and Python procedures with autonomous annotation guidance.
    \item \textbf{One-shot skill adaptation.} We introduce an adaptation stage that integrates target-specific clinical knowledge and delineation conventions from a single expert recording, enabling the induced skills to transfer to unseen targets without task-specific model retraining.
    \item \textbf{Validation across diverse segmentation tasks.} On seven anatomical and pathological targets spanning MRI and CT, \emph{MASTER} achieves the highest mean Dice among the compared methods, outperforms skill-building baselines on every target, and yields skills that transfer between frontier MLLMs.
\end{itemize}

\section{Related work}
\label{sec:related_work}
\begin{figure*}[t]
    \centering
    \includegraphics[width=\textwidth]{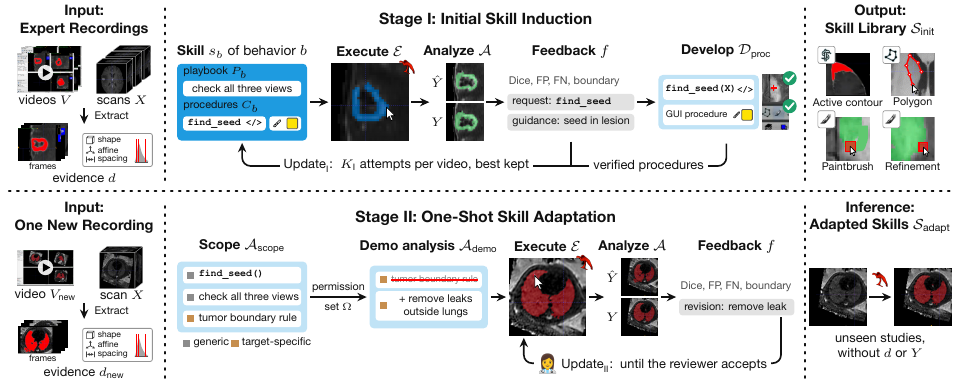}
    \caption{\textbf{Overview of MASTER.}
    Both stages share one loop: $\mathcal{E}$ follows the current skill in
    ITK-SNAP, and $\mathcal{A}$ compares its mask with the reference.
    In Stage~I (top), expert recordings and the feedback yield guidance and
    verified procedures, forming the initial skill library
    $\mathcal{S}_{\mathrm{init}}$ with one skill per segmentation behavior.
    In Stage~II (bottom), one new recording adapts this library: scope analysis
    fixes the editable content $\Omega$, demonstration analysis writes the first
    revision, and the feedback refines it until a reviewer accepts.
    At inference, the adapted skills $\mathcal{S}_{\mathrm{adapt}}$ segment
    unseen studies without a recording or reference.}
    \label{fig:architecture}
\end{figure*}

\paragraph{Medical image segmentation: from models to agents.}
Recent advances in medical image segmentation have moved from task-specific supervised models~\cite{isensee2021nnu}, which must be retrained on annotated data for every new target, to promptable models that specify the target at inference through spatial interactions~\cite{kirillov2023segment,isensee2025nninteractive}, text~\cite{zhao2025large,rokuss2026voxtell}, or in-context examples~\cite{li2026unimedseg,chen2026shifting}.
Although they remove the need for retraining, text-prompted models are restricted to the concepts covered in training, in-context models depend on the number and choice of annotated examples~\cite{li2026unimedseg}, and interactive models, although open-set, require an expert to supply prompts for every case and remain hard to guide toward thin and tubular structures, which points, boxes, and scribbles describe poorly~\cite{isensee2026nninteractive}.
Early medical agents call such models as off-the-shelf tools according to the user's request~\cite{li-etal-2024-mmedagent}.
Inspired by how annotators interact with such models, recent studies~\cite{zhu2025segagent,liu2026medsam,Jiang_2026_CVPR,isensee2026nninteractive} let an MLLM agent take over the prompting, either by training a policy on simulated interaction trajectories~\cite{zhu2025segagent,liu2026medsam,Jiang_2026_CVPR}, so far on 2D images as reinforcement learning exploration becomes intractable in 3D volumes~\cite{liao2020iteratively}, or by following a hand-written skill~\cite{isensee2026nninteractive}.
However, two limitations remain.
First, the mask is still generated by the pretrained network, whose predictions the agent can only guide and refine, so structures that prompts describe poorly remain difficult~\cite{isensee2026nninteractive}.
Second, how the agent interacts is fixed in advance by a trained policy or a hand-written skill, so it carries neither the procedure nor the delineation conventions of a particular expert, which differ even for the same structure~\cite{geuze2005mr,yushkevich2015quantitative}.
Agents that instead operate medical imaging software directly are not tied to a segmentation network, yet their multi-step workflows remain unreliable despite access to its tools~\cite{shen2026medopenclaw,shakeel2026medspot}, which suggests that the software alone does not provide the procedure an expert follows.
We therefore let the agent produce the 3D mask with the standard tools of the annotation software, such as active contours, polygons, and paintbrushes, rather than through a pretrained network, and learn from screen recordings of experts both how to operate these tools and the annotation rules and conventions the expert follows.

\paragraph{Learning reusable skills for agents.}
A skill is a document that a general agent~\cite{yao2022react} loads to learn how experienced users carry out a specialized task.
It is usually written by hand, including for medical segmentation~\cite{isensee2026nninteractive}, or with authoring tools~\cite{anthropic_skill_creator,openai_skill_creator}, which leaves it to the author to work out and specify the procedure.
Learning skills from human demonstrations instead derives the procedure from what the expert does: the expert only performs the task, and the recording is converted into action trajectories~\cite{song2026watch} or distilled into tutorials, teaching traces, and textual skills~\cite{bai2026demo2tutorial,zhang2026showui,huang2026work2skill}.
These demonstration-based methods have so far targeted general desktop tasks~\cite{NEURIPS2024_5d413e48}, where repeating the demonstrated workflow on variants of the same task is sufficient~\cite{zhang2026showui,huang2026work2skill}.
A complementary direction removes the human altogether: agents learn from their own attempts, turning the feedback from failed trials into written lessons~\cite{NEURIPS2023_1b44b878} or into skills that are kept only when execution verifies them~\cite{wang2023voyager,wang2025inducing,zhang2026agentic}, which makes what they learn reliable but limits it to what the agent can discover.
Medical annotation fits neither setting.
Where to place a seed, which threshold to choose, and where a boundary ends change with every image, so a demonstrated workflow cannot simply be repeated.
These decisions also follow conventions that vary between experts~\cite{geuze2005mr,yushkevich2015quantitative}, which an agent cannot discover from its own attempts and a recording shows only through the expert's actions.
We therefore combine both directions: expert recordings supply these conventions, and execution against a reference annotation verifies what is learned from them.
To handle image-dependent decisions, each skill pairs executable procedures that compute them from the image with a textual playbook of the expert's annotation rules.
Since software operation transfers across targets whereas annotation rules do not, we learn in two stages: Stage~I builds an initial skill library from source demonstrations, and Stage~II adapts it to an unseen target from one demonstration.
Stage~II first revises only the target-specific content from the demonstration, keeping the transferable operation, and then refines the library with execution feedback on the target.

\section{Method}
\label{sec:method}

\subsection{Problem formulation and overview}
\label{sec:problem_formulation}
Our goal is to teach an agent to perform 3D medical image segmentation in interactive annotation software by observing how
experts annotate in the same software. We instantiate it with ITK-SNAP~\cite{py06nimg}. Given a new study $X$ and a task
specification $q$ describing the target and annotation requirements, the agent
uses an acquired skill library to operate the software and produce a segmentation.
The library is built from expert screen recordings, with reference masks
providing feedback during skill building.

A demonstration $(V,X,Y,q)$ consists of a screen recording $V$ of an expert
annotating a study $X$ for task $q$ in the software, and the resulting reference
mask $Y$. Recordings are plain screen captures, without logged mouse or keyboard
events. Because anatomical structures differ in shape and intensity, experts use
different tools for different targets. The recorded workflows cover four
\emph{segmentation behaviors}: initialization with an active contour, a polygon,
or the paintbrush, and, when necessary, paintbrush refinement (see the supplementary material).
From each demonstration, we extract frames of $V$, sampled at regular intervals
and at the boundaries of screen changes, together with the metadata (shape, affine matrix, and voxel spacing) and intensity
percentiles of $X$, as the evidence $d=\textsc{Extract}(V,X)$. The extraction is
deterministic and involves no model.

As shown in \cref{fig:architecture}, skill building has two stages.
\textbf{Stage~I: Initial skill induction} converts demonstrations and execution
feedback into an initial library $\mathcal{S}_{\mathrm{init}}$ of reusable
procedures and annotation guidance. \textbf{Stage~II: One-shot skill adaptation}
revises this library for a new segmentation target using one additional expert recording
and reference feedback on its study, until a human reviewer accepts the result.
The resulting library $\mathcal{S}_{\mathrm{adapt}}$ is then held fixed and
segments unseen studies without demonstrations, reference masks, or a reviewer.
\Cref{alg:skill_building} summarizes both stages.

\subsection{Skill representation and shared agents}
\label{sec:skill_framework}
\paragraph{Skill representation.}
A \emph{skill} $s_b=(C_b,P_b)$ for a segmentation behavior $b$ pairs procedures $C_b$
with a textual playbook $P_b$, and a \emph{skill library} $\mathcal{S}=\{s_b\}$ holds
one skill per behavior. The procedures in $C_b$ are operations
the agent can invoke or follow, including
\emph{GUI procedures}, action sequences in the software, and \emph{analysis routines},
Python functions that compute a quantity from the image. The playbook $P_b$ states which
operation to choose, how its parameters depend on the image, and what to check before continuing.

\paragraph{Execution and outcome analysis.}
Both stages share two agents: an execution agent $\mathcal{E}$, which operates
the software with the current skills, and an outcome analysis agent $\mathcal{A}$,
which evaluates the result and proposes skill revisions.
At step $t$, $\mathcal{E}$ selects
an action $a_t$ according to
\begin{equation}
    a_t \sim \pi_{\mathrm{exec}}(\cdot\mid o_t,h_t,q,\mathcal{S},d),
    \label{eq:skill_execution}
\end{equation}
where $\pi_{\mathrm{exec}}$ is the policy of $\mathcal{E}$, given by an MLLM used without any training, so that the skills act only through its context. $o_t$ is the current workspace observation,
$h_t=(o_1,a_1,\ldots,o_{t-1},a_{t-1})$ is the interaction history, and $d$
is the demonstration evidence (\cref{sec:problem_formulation}), which $\mathcal{E}$ receives in Stage~I.
An execution returns $(\tau,\hat{Y})=\mathcal{E}(X,q,\mathcal{S};d)$,
where $\tau$ is the interaction trajectory and $\hat{Y}$ is the saved mask,
if available. $\mathcal{E}$ never sees the reference mask $Y$.
The outcome analysis agent $\mathcal{A}$ then inspects $\tau$ and compares $\hat{Y}$ with $Y$.
In both stages, it receives the Dice score, the false-positive
and false-negative voxel counts, and the boundary distances on the target label,
so that it can distinguish over-segmentation, under-segmentation, and boundary
errors, and returns feedback $f=\mathcal{A}(\tau,\hat{Y},Y;d,q)$, which drives the
stage-specific skill revisions below. Skill examples and agent
prompts are provided in the supplementary material.

\subsection{Stage I: Initial skill induction}
\label{sec:initial_induction}
\begin{algorithm}[t]
\caption{Video-guided skill induction and adaptation}
\label{alg:skill_building}
\small
\begingroup
\algrenewcommand{\algorithmicindent}{1em}
\begin{algorithmic}[1]
\Require Source demonstrations $\{\mathcal{V}_b\}_b$; budget $K_{\mathrm{I}}$;
\Statex \hphantom{\textbf{Require: }}new demonstration $(V_{\mathrm{new}},X,Y,q)$
\Ensure Adapted skill library $\mathcal{S}_{\mathrm{adapt}}$
\Statex {\color{black!55}\itshape // Stage I: Induce initial skills (\cref{sec:initial_induction})}
\ForAll{behaviors $b$}
    \State $s_b\gets\textsc{Generate}\big(\textsc{Extract}(V_{b,1},X_{b,1}),q_{b,1}\big)$
    \ForAll{$(V,X,Y,q)\in\mathcal{V}_b$ in order}
        \State $d\gets\textsc{Extract}(V,X)$
        \For{$r=1,\ldots,K_{\mathrm{I}}$}
            \State $(\tau,\hat{Y})\gets\mathcal{E}(X,q,\{s_b\};d)$;\ \ $f\gets\mathcal{A}(\tau,\hat{Y},Y;d,q)$
            \State $s_b\gets\textsc{Update}_{\mathrm{I}}(s_b,f,\tau)$
        \EndFor
        \State $s_b\gets$ evaluated version with the highest Dice
    \EndFor
\EndFor
\State $\mathcal{S}_{\mathrm{init}}\gets\{s_b\}_b$
\Statex {\color{black!55}\itshape // Stage II: Adapt to a new target (\cref{sec:skill_adaptation})}
\State $\Omega\gets\textsc{Resolve}\big(\mathcal{A}_{\mathrm{scope}}(\mathcal{S}_{\mathrm{init}},q)\big)$
\State $d_{\mathrm{new}}\gets\textsc{Extract}(V_{\mathrm{new}},X)$
\State $\mathcal{S}\gets\textsc{Update}_{\mathrm{demo}}\big(\mathcal{S}_{\mathrm{init}},\mathcal{A}_{\mathrm{demo}}(\mathcal{S}_{\mathrm{init}},q,d_{\mathrm{new}},\Omega);\Omega\big)$
\Loop
    \State $(\tau,\hat{Y})\gets\mathcal{E}(X,q,\mathcal{S};\varnothing)$;\ \ $f\gets\mathcal{A}(\tau,\hat{Y},Y;q)$
    \State \textbf{if} the reviewer accepts \textbf{then return} $\mathcal{S}_{\mathrm{adapt}}\gets\mathcal{S}$
    \State $\mathcal{S}\gets\textsc{Update}_{\mathrm{II}}(\mathcal{S},f)$
\EndLoop
\end{algorithmic}
\endgroup
\end{algorithm}

Annotation tools are operated the same way regardless of the target, whereas
seeds, thresholds, and boundary rules depend on it. Stage~I therefore learns
each behavior once, from several demonstrations on \emph{source} targets
(\cref{fig:architecture}, top), on which the tool procedures are built and
verified. The procedures and the playbook of each resulting skill both mix
content that holds for any target with content tied to the source targets.
Stage~II starts from this library and first revises the latter for a new
target from a single recording.

For each of the four behaviors $b$, we induce $s_b$ from its demonstrations
$\mathcal{V}_b=\{(V_{b,i},X_{b,i},Y_{b,i},q_{b,i})\}_{i=1}^{n_b}$,
processed in order. No skill exists beforehand: $\mathcal{A}$ writes the first
candidate from the evidence of the first recording,
$s_b=\textsc{Generate}(d_{b,1},q_{b,1})$, with a playbook and no procedures. Each
demonstration then drives a loop of execution, outcome analysis, and skill update.

\paragraph{Demonstration-guided execution.}
To verify the current skill $s_b$, $\mathcal{E}$ executes it on the study $X_{b,i}$ of the
$i$-th demonstration, repeating the expert's workflow with the evidence
$d_{b,i}=\textsc{Extract}(V_{b,i},X_{b,i})$. Its $r$-th attempt yields
a mask $\hat{Y}^{(r)}$ and a trajectory $\tau^{(r)}$, which reproduces the
expert's operations and from which the GUI procedures are later built.
$\mathcal{A}$ then compares the
attempt with the evidence $d_{b,i}$ and the reference $Y_{b,i}$. Its feedback has two parts,
\begin{equation}
    f^{(r)}=\big(\Delta_P^{(r)},\mathcal{Q}^{(r)}\big)
    =\mathcal{A}\big(\tau^{(r)},\hat{Y}^{(r)},Y_{b,i};d_{b,i},q_{b,i}\big),
    \label{eq:stage1_analysis}
\end{equation}
where $\Delta_P^{(r)}$ is
playbook guidance for judgments such as when to stop and what to check, and
$\mathcal{Q}^{(r)}$ requests analysis routines for quantities to be computed
from the image, such as a seed location or a threshold.

\paragraph{Procedure development and playbook update.}
Stage~I separates tool making from tool use~\cite{cai2024large}: a procedure development agent
$\mathcal{D}_{\mathrm{proc}}$ writes the procedures, and $\mathcal{E}$ uses
them. After each attempt, $\mathcal{D}_{\mathrm{proc}}$ writes the
procedures as callable functions~\cite{wang2025inducing}: an analysis routine
for each request in $\mathcal{Q}^{(r)}$, and a GUI procedure for each action
segment of $\tau^{(r)}$ that changed the software state. Quantities that vary
across studies, such as the brush size, are arguments or return
values of these functions. A procedure is admitted to $C_b$ only after it
is verified on the source study. An analysis routine must agree with the
reference, \eg, a returned seed lies in the reference mask, and a failing routine
is returned to $\mathcal{D}_{\mathrm{proc}}$ with the check result for revision~\cite{chen2024teaching}.
A GUI procedure must reproduce, when re-executed in a fresh ITK-SNAP session, the
software state reached in $\tau^{(r)}$.

The guidance in $\Delta_P^{(r)}$ is deduplicated against $P_b$~\cite{zhang2026agentic}
and enters the playbook as a candidate, which is promoted once an attempt using it
improves the Dice on the study and retired after repeated attempts without improvement.
Procedure development and this playbook update form $\textsc{Update}_{\mathrm{I}}$ in
\cref{alg:skill_building}. Its exact rules are given in the supplementary material.

\paragraph{Version selection between demonstrations.}
Each demonstration receives a budget of $K_{\mathrm{I}}$ attempts. The version
of the skill, procedures and playbook together, that reached the highest Dice on $X_{b,i}$ is carried to
the next demonstration, where the same promotion and retirement rules apply to
the inherited skill. After the last demonstration, the four retained skills form
the initial library
$\mathcal{S}_{\mathrm{init}}=\{s_{\mathrm{ac}},s_{\mathrm{poly}},s_{\mathrm{brush}},s_{\mathrm{refine}}\}$,
one for each of active-contour, polygon, and paintbrush initialization and
paintbrush refinement.

\subsection{Stage II: One-shot skill adaptation}
\label{sec:skill_adaptation}
Stage~II adapts $\mathcal{S}_{\mathrm{init}}$ to a new target from a single
demonstration $(V_{\mathrm{new}},X,Y,q)$. Adaptation
proceeds in three steps (\cref{fig:architecture}, bottom): scope analysis fixes
what demonstration analysis may edit, demonstration analysis writes a first revision,
and outcome-guided refinement improves it with the shared agents
$\mathcal{E}$ and $\mathcal{A}$ until a human reviewer accepts the result.

\paragraph{Scope analysis.}
Tool mechanics and target-dependent assumptions can occur within the same
procedure or playbook rule, and only the latter should change with the target.
A scope analysis agent $\mathcal{A}_{\mathrm{scope}}$ therefore classifies
every procedure field and every nonempty playbook line of the skills for the
behaviors in $V_{\mathrm{new}}$ as generic, target-specific, or mixed, given the task specification $q$.
Generic content describes transferable software operations, such as saving a mask or converting coordinates. Target-specific content includes modality selection, localization, intensity assumptions, inclusion criteria, and target-dependent stopping rules. Mixed entries contain both.
A deterministic resolver then turns these labels into the permission set
$\Omega=\textsc{Resolve}\big(\mathcal{A}_{\mathrm{scope}}(\mathcal{S}_{\mathrm{init}},q)\big)$.
In the first revision, generic content cannot be modified, whereas all fields of target-specific procedures and playbook rules, including code and text, can be edited. For mixed content, only the selected target-related parts can be edited.
The formal definition of $\Omega$ is given in the supplementary material.

\paragraph{Demonstration analysis and initial update.}
To transfer $\mathcal{S}_{\mathrm{init}}$ to the new target's segmentation task $q$, a demonstration analysis agent $\mathcal{A}_{\mathrm{demo}}$ makes a preliminary update of $\mathcal{S}_{\mathrm{i
nit}}$ based on the information from $V_{\mathrm{new}}$.
We form the evidence
$d_{\mathrm{new}}=\textsc{Extract}(V_{\mathrm{new}},X)$ as in Stage~I, and $\mathcal{A}_{\mathrm{demo}}$ interprets it and
proposes revisions within $\Omega$:
\begin{align}
 &(\Delta_{\mathrm{demo}},\mathcal{N}_{\mathrm{demo}})
 =\mathcal{A}_{\mathrm{demo}}(\mathcal{S}_{\mathrm{init}},q,d_{\mathrm{new}},\Omega),\nonumber\\
 &\mathcal{S}^{(1)}
 =\textsc{Update}_{\mathrm{demo}}(\mathcal{S}_{\mathrm{init}},
           \Delta_{\mathrm{demo}},\mathcal{N}_{\mathrm{demo}};\Omega).
 \label{eq:adapt_knowledge_update}
\end{align}
Here $\Delta_{\mathrm{demo}}$ replaces existing fields or text, and $\mathcal{N}_{\mathrm{demo}}$ adds new target-specific procedures. 
Each replacement names the frames, volume, or task entries that support it, and $\textsc{Update}_{\mathrm{demo}}$ applies it only after checking this support and $\Omega$. Content outside $\Omega$ is retained. 
New \emph{interpreted procedures}, written in text for $\mathcal{E}$ to follow rather than as code, specify preconditions, ordered steps, postconditions, and non-applicability conditions, and remain unverified. Neither this analysis nor scope analysis receives $Y$.

\begin{table*}[t]
    \centering
    \caption{\textbf{Binary segmentation.}
    Dice ($\uparrow$) on seven targets, with modalities colored as MRI (blue) or CT (red).
    $*$, $\dagger$: training exposure to the dataset source or
    to the target concept. Green: gain over Skill Creator with the same model. Best in \textbf{bold}, second best \underline{underlined}.}
    \label{tab:main_comparison}
    \begingroup
    \small
    \setlength{\tabcolsep}{7pt}
    \renewcommand{\arraystretch}{1.04}
    \newcommand{\datasethead}[1]{\begin{tabular}[b]{@{}c@{}}#1\end{tabular}}
    \newcommand{\dl}[1]{\rlap{\hspace{2.5pt}{\scriptsize\textcolor{green!38!black}{+#1}}}}
    \resizebox{\textwidth}{!}{%
    \begin{tabular}{@{}l|c@{\hspace{16pt}}cc@{\hspace{15pt}}c@{\hspace{17pt}}|ccc|c@{\hspace{20pt}}}
        \toprule
        Method
            & \datasethead{Fetal\\Lung}
            & \datasethead{Fetal Brain\\Thalamus}
            & \datasethead{Adult Brain\\Hippocampus}
            & \datasethead{Adult Abd.\\IVC}
            & \datasethead{Fetal Brain\\Abnormal Vent.}
            & \datasethead{Pediatric MOGAD\\Lesion}
            & \datasethead{Adult Meningioma\\ET}
            & \datasethead{Mean\\Dice $\uparrow$} \\
            
        Modality
            & \textcolor{blue!65!white}{T2w}
            & \textcolor{blue!65!white}{T2w}
            & \textcolor{blue!65!white}{T1w}
            & \textcolor{red!80!black}{CT}
            & \textcolor{blue!65!white}{T2w}
            & \textcolor{blue!65!white}{FLAIR}
            & \textcolor{blue!65!white}{T1C}
            & \\
        \midrule
        \multicolumn{9}{@{}l}{\textit{Promptable segmentation models}} \\
        \addlinespace[2pt]
        SAT-Pro              & 0.001 & 0.000 & 0.002 & \textbf{0.934}$^{*}$ & 0.027 & 0.256 & \underline{0.904}$^{*}$ & 0.303 \\
        VoxTell              & $0.000^{\dagger}$ & \textbf{0.842}$^{\dagger}$ & \textbf{0.776}$^{*}$ & \textbf{0.934}$^{*}$ & $0.874^{\dagger}$ & 0.280 & $0.889^{*}$ & \underline{0.656} \\
        UniMedSeg (Language) & 0.224 & 0.489 & $0.653^{*}$ & 0.030 & 0.070 & 0.040 & 0.108 & 0.231 \\
        UniMedSeg (ICL)      & \textbf{0.921} & 0.515 & $0.676^{*}$ & 0.424 & \underline{0.917} & 0.090 & 0.883 & 0.632 \\
        nnInteractive Agent  & 0.736 & 0.557 & $0.162^{*}$ & $0.678^{*}$ & 0.628 & 0.224 & 0.824 & 0.544 \\
        \midrule
        \multicolumn{9}{@{}l}{\textit{Skill-building methods}} \\
        \addlinespace[2pt]
        Claude Skill Creator              & 0.597 & 0.317 & 0.289 & 0.271 & 0.497 & 0.148 & 0.748 & 0.410 \\
        Codex Skill Creator                  & 0.846 & 0.409 & 0.383 & 0.024 & 0.709 & 0.351 & 0.869 & 0.513 \\
        \midrule
        \textbf{Ours (Claude)}               & 0.809\dl{.212} & 0.570\dl{.253} & 0.568\dl{.279} & 0.637\dl{.366} & 0.645\dl{.148} & \underline{0.425}\dl{.277} & 0.888\dl{.140} & 0.649\dl{.239} \\
        \textbf{Ours (Codex)}                & \underline{0.877}\dl{.031} & \underline{0.808}\dl{.399} & \underline{0.736}\dl{.353} & \underline{0.744}\dl{.720} & \textbf{0.937}\dl{.228} & \textbf{0.577}\dl{.226} & \textbf{0.912}\dl{.043} & \textbf{0.799}\dl{.286} \\
        \bottomrule
    \end{tabular}%
    }
    \endgroup
\end{table*}
 
\paragraph{Outcome-guided refinement.}
Starting from $\mathcal{S}^{(1)}$, each round executes the candidate library, analyzes
the outcome, and updates the library. In round $r$, $\mathcal{E}$ applies the candidate library $\mathcal{S}^{(r)}$ to $X$
without the evidence $d_{\mathrm{new}}$,
\begin{equation}
 (\tau^{(r)},\hat{Y}^{(r)})
 =\mathcal{E}(X,q,\mathcal{S}^{(r)};\varnothing),
 \label{eq:adapt_rollout}
\end{equation}
as no recording of the study exists at test time, so the demonstration can act only
through the library. $\mathcal{E}$ receives neither $Y$ nor the outcome-review artifacts,
invokes or follows the procedures in the live workspace, and records its actions,
observations, and deviations.
After the output is saved, $\mathcal{A}$ returns reference-grounded feedback
$f^{(r)}=\mathcal{A}(\tau^{(r)},\hat{Y}^{(r)},Y;q)$. At this stage, $\mathcal{A}$ does not revisit $d_{\mathrm{new}}$, prioritizing
segmentation quality over fidelity to the demonstrated actions.
In addition to the measurements of \cref{sec:skill_framework}, the analysis receives images of the error regions, since adapting to a new target is mainly a question of where the boundary lies, which the measurements alone do not show.

Unlike the first revision, which is restricted to $\Omega$, the feedback may revise any
part of the library, and a procedure that first appears during execution is added only
with a complete, reusable definition. Applying the revisions yields the next candidate:
\begin{equation}
 \mathcal{S}^{(r+1)}
 =\textsc{Update}_{\mathrm{II}}(\mathcal{S}^{(r)},f^{(r)}).
 \label{eq:adapt_outcome_update}
\end{equation}

Since stopping requires weighing the mask, its Dice, and the skills that produced it together, a human reviewer, who does not edit the skills, decides after each round whether a further update is needed (examples in the supplementary material). When none is requested, adaptation stops and the last evaluated library is returned as $\mathcal{S}_{\mathrm{adapt}}$.

\paragraph{Inference.}
At test time, the agent applies $\mathcal{S}_{\mathrm{adapt}}$ to unseen studies of the target.
It follows the expert's choice of tools in $V_{\mathrm{new}}$, which reflects the target: if the expert initialized the mask with an active contour and refined it with the paintbrush, the agent executes the adapted skills for these two behaviors.

\section{Experiments}
\label{sec:experiments}
We evaluate \emph{MASTER} along three dimensions: segmentation accuracy against promptable segmentation models and skill-building methods (\cref{sec:rq_segmentation}), the contributions of the initial skill library and one-shot adaptation (\cref{sec:rq_initial_skills}), and the transfer of adapted skills across models (\cref{sec:rq_model_transfer}).

\subsection{Experimental setup}
\begin{table}[t]
    \centering
    \caption{\textbf{Multi-label segmentation.} Per-label and average Dice
    ($\uparrow$), tokens in millions ($\downarrow$), and time in minutes ($\downarrow$).
    SC: Skill Creator. Best Dice in bold, second best underlined.}
    \label{tab:multilabel_comparison}
    \begingroup
    \small
    \setlength{\tabcolsep}{0pt}
    \renewcommand{\arraystretch}{1.12}
    \newcommand{\mlcell}[2]{\makebox[#1\columnwidth][c]{#2}}
    \newcommand{\mlmethod}[1]{\makebox[.28\columnwidth][l]{#1}}
    \newcommand{\mlsummary}{\mlcell{.12}{--} & \mlcell{.14}{--} & \mlcell{.12}{--}}
    \makebox[\columnwidth][l]{\textbf{(a) Abdominal CT}}\par\vspace{3pt}
    \begin{tabular}{@{}lccccc@{}}
        \toprule
        \mlmethod{Method} & \mlcell{.17}{IVC} & \mlcell{.17}{Liver}
            & \mlcell{.12}{Avg.} & \mlcell{.14}{Tokens} & \mlcell{.12}{Time} \\
        \midrule
        Claude SC & 0.271 & 0.863 & \mlcell{.12}{0.567} & \mlcell{.14}{2.35} & \mlcell{.12}{10.25} \\
        Codex SC & 0.024 & 0.759 & \mlcell{.12}{0.392} & \mlcell{.14}{15.47} & \mlcell{.12}{42.40} \\
        \addlinespace[3pt]
        \textbf{Ours (Claude)} & \underline{0.637} & \underline{0.902} & \mlcell{.12}{\underline{0.770}} & \mlcell{.14}{3.25} & \mlcell{.12}{14.36} \\
        \textbf{Ours (Codex)} & \textbf{0.744} & \textbf{0.935} & \mlcell{.12}{\textbf{0.840}} & \mlcell{.14}{9.12} & \mlcell{.12}{28.81}  \\
        \bottomrule
    \end{tabular}
    \par\vspace{8pt}
    \makebox[\columnwidth][l]{\textbf{(b) Meningioma MRI (FLAIR \& T1C)}}\par\vspace{3pt}
    \begin{tabular}{@{}lcccccc@{}}
        \toprule
        \mlmethod{Method} & \mlcell{.1133}{ET} & \mlcell{.1134}{NETC}
            & \mlcell{.1133}{SNFH} & \mlcell{.12}{Avg.}
            & \mlcell{.14}{Tokens} & \mlcell{.12}{Time} \\
        \midrule
        Claude SC & 0.748 & 0.151 & 0.585 & \mlcell{.12}{0.495} & \mlcell{.14}{2.25} & \mlcell{.12}{9.34} \\
        Codex SC & 0.869 & \underline{0.624} & 0.805 & \mlcell{.12}{\underline{0.766}} & \mlcell{.14}{32.54} & \mlcell{.12}{43.05} \\
        \addlinespace[3pt]
        \textbf{Ours (Claude)} & \underline{0.888} & 0.515 & \underline{0.807} & \mlcell{.12}{0.737} & \mlcell{.14}{4.89} & \mlcell{.12}{20.11} \\
        \textbf{Ours (Codex)} & \textbf{0.912} & \textbf{0.832} & \textbf{0.828} & \mlcell{.12}{\textbf{0.857}} & \mlcell{.14}{27.01} & \mlcell{.12}{28.14} \\
        \bottomrule
    \end{tabular}
    \endgroup
\end{table}

\begin{figure*}[t]
    \centering
    \includegraphics[width=\textwidth]{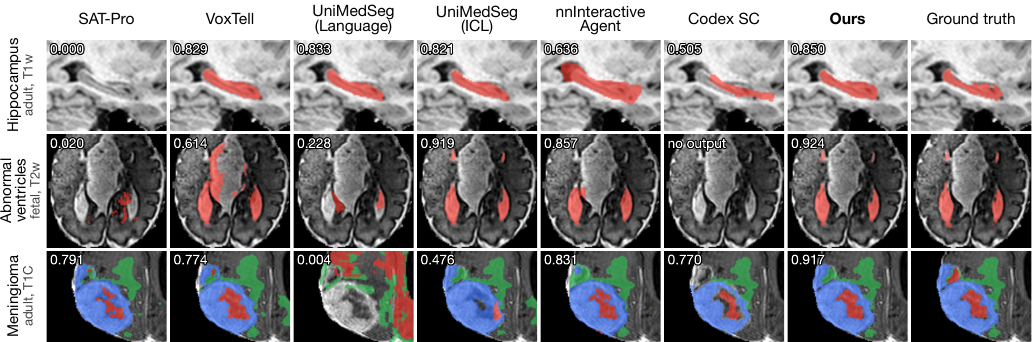}
    \caption{\textbf{Qualitative comparison on three targets.}
    Each row shows one test study, with Dice in the corner
    (averaged over the three labels for meningioma).
    For the abnormal ventricles, nnInteractive Agent is shown after one corrective
    instruction (see the supplementary material).
    For meningioma, \textcolor[HTML]{E5352B}{\textbf{NETC}} is red,
    \textcolor[HTML]{2AA84A}{\textbf{SNFH}} green, and \textcolor[HTML]{2F6BFF}{\textbf{ET}} blue. SNFH is
    segmented on FLAIR and shown here on T1C.
    }
    \label{fig:qualitative}
\end{figure*}

\paragraph{Datasets.}
We evaluate \emph{MASTER} on seven 3D segmentation targets, four anatomical structures and three pathologies, in MRI and CT of fetal, pediatric, and adult subjects (\cref{tab:main_comparison}), drawn from two groups of data.
(1)~\emph{Public datasets} provide the adult hippocampus (OASIS~\cite{marcus2010oasis}, ADNI~\cite{adni}, and CANDI~\cite{kennedy2012candishare}), the inferior vena cava (IVC; FLARE22~\cite{ma_unleashing_2024}), the enhancing tumor (ET) of adult meningioma (BraTS~2023~\cite{labella2023brats,labella2024meningioma}), and the fetal thalamus (CRL fetal atlas~\cite{bagheri_mri_2026} and dHCP~\cite{eyre2021dhcp}).
(2)~\emph{Held-out in-house data} complement them, because several public sources are in the training data of the promptable baselines (marked $*$ in \cref{tab:main_comparison}): fetal lungs, abnormal fetal lateral ventricles, and pediatric lesions of myelin oligodendrocyte glycoprotein antibody-associated disease (MOGAD).
Hippocampus references are from Neuromorphometrics, Inc.~\cite{landman2019miccai}. All other references and the recordings were produced by clinical experts for this study.
Each data source provides five test studies, and MOGAD three, for 48 in total. No target appears in the source demonstrations of Stage~I, and the study used for Stage~II adaptation is excluded from testing.
Two targets extend to multi-label segmentation on the same studies (\cref{tab:multilabel_comparison}): the IVC with the liver, and the ET with the non-enhancing tumor core (NETC) on contrast-enhanced T1-weighted (T1C) images and the surrounding non-enhancing FLAIR hyperintensity (SNFH) on fluid-attenuated inversion recovery (FLAIR) images.

\paragraph{Baselines.}
We compare against (1)~\emph{promptable segmentation models}: nnInteractive Agent~\cite{isensee2026nninteractive}, in which an MLLM agent supplies the prompts, VoxTell~\cite{rokuss2026voxtell}, SAT-Pro~\cite{zhao2025large}, and the language-driven and in-context learning (ICL) variants of UniMedSeg~\cite{li2026unimedseg}, the latter with our adaptation study and its mask as its example,
and (2)~\emph{skill-building methods}: Anthropic's Skill Creator~\cite{anthropic_skill_creator} and OpenAI's Skill Creator~\cite{openai_skill_creator}, denoted Claude and Codex Skill Creator after their agents, each building its skills from the target demonstration and its reference mask, with the same executor as our framework.

\paragraph{Implementation details.}
The initial library is built from 16 expert demonstrations on glioma (BraTS~2023~\cite{baid2021brats,menze2015brats,bakas2017advancing}) and brain metastasis (UCSF-BMSR~\cite{Rudie2024UCSFBMSR}) studies, four per segmentation behavior and annotated under the BraTS Lighthouse protocol~\cite{amiruddin2025lighthouse,maleki2025bratsmets}, with $K_{\mathrm{I}}=5$ attempts each. Each target is then adapted from its own copy of this library and a single recording, until a reviewer accepts the result.
We run \emph{MASTER} with Claude Code and Claude Sonnet~5.5~\cite{anthropic2026sonnet55} (Claude) and with the Codex CLI and GPT-6.1~Sol~\cite{openai2026gpt61sol} (Codex), both at low reasoning effort, and add a self-hosted Qwen3.8-27B~\cite{qwen2026qwen38_27b} (Qwen) for cross-model transfer.
The agents operate ITK-SNAP~4.2.2 on a virtual display through screenshots and emulated mouse and keyboard input.
Each run is limited to 400 GUI actions and 60 minutes per target, and each test study is run three times. Run-to-run variation, baseline prompts and preprocessing, and further details are in the supplementary material.

\paragraph{Metrics.}
We report Dice against expert references, execution tokens, and wall-clock time. Token counts include cached input and are best compared between runs of the same model. Each score is the mean over the three runs of every test study, and a run that exceeds its limit counts as a Dice of 0.

\subsection{Comparison with existing methods}
\label{sec:rq_segmentation}
\paragraph{Promptable segmentation models.}
\Cref{tab:main_comparison} compares \emph{MASTER} with promptable segmentation models on seven targets unseen by our skills.
Ours (Codex) achieves the highest mean Dice, 0.799 versus 0.656 for the best promptable model, and the best or second-best score on all seven targets, three of them the best.
Promptable models are accurate on targets covered by their training data but degrade sharply elsewhere: each of them falls to 0.162 or below on at least one target, while the lowest score of Ours (Codex) is 0.577, on MOGAD, a rare disease~\cite{hor2023epidemiology} with hazy T2-hyperintense lesions, on which no promptable model exceeds 0.280.
Conversely, those with training exposure remain ahead on the IVC and hippocampus (0.934 and 0.776 versus 0.744 and 0.736).
Skills learned from demonstrations thus extend segmentation to targets on which existing models perform poorly, while supervised training remains preferable where large annotated data exist.

\paragraph{Skill-building methods.}
Given the same demonstration and model, \emph{MASTER} outperforms Skill Creator on every target, with Dice gains ranging from 0.031 to 0.720 for Codex and from 0.140 to 0.366 for Claude.
It also holds for multi-label segmentation (\cref{tab:multilabel_comparison}): the average Dice rises for both models on both datasets (0.392 to 0.840 with Codex on abdominal CT), most on the hardest labels: the IVC, similar in intensity to the adjacent liver, and the NETC, annotated freehand with the paintbrush.
We attribute this gap to how a skill is obtained: Skill Creator writes it from the recording, which shows what the expert did but not how each image-dependent decision was reached. \emph{MASTER} instead has the agent perform the annotation and keeps the procedures that execution verifies (\cref{sec:rq_initial_skills}).
With Codex, \emph{MASTER} is also cheaper than Skill Creator in tokens and time on both datasets, whereas with Claude it costs more for a higher Dice.

\paragraph{Qualitative analysis.}
\Cref{fig:qualitative} shows one test study for three targets.
On the hippocampus, appearance alone does not show where the structure ends: its anterior border with the amygdala is hard to discern on MRI, and protocols place both ends differently~\cite{konrad2009defining}. \emph{MASTER} and the models trained on this data end where the reference does, whereas SAT-Pro returns no mask, nnInteractive Agent runs past both ends, and Codex Skill Creator is shifted anteriorly.
On the abnormal ventricles, VoxTell and nnInteractive Agent include a neighboring fluid-filled space that is not part of the ventricles but is also bright on T2-weighted (T2w) images. A follow-up instruction to remove it raises the Dice of nnInteractive Agent on this study from 0.495 to 0.857, yet part of it remains, whereas \emph{MASTER} excludes it without such a correction.
On meningioma, the annotation protocol~\cite{labella2023brats,amiruddin2025lighthouse} defines which tissue belongs to each of the three labels: UniMedSeg labels tissue outside the tumor when prompted by language and misplaces the NETC when prompted by an example, while \emph{MASTER} follows the protocol and mislabels only the center of a small adjacent component.
All three cases call for knowledge of the target beyond its appearance, which \emph{MASTER} takes from the demonstration.

\subsection{Role of initial skills and adaptation}
\label{sec:rq_initial_skills}
\begin{table}[t]
    \centering
    \caption{\textbf{Initial skills and adaptation for each initialization.}
    Meningioma ET, with the initial mask from active contours, polygon,
    or paintbrush. Dice ($\uparrow$), execution tokens in millions (Tok.,
    $\downarrow$), and time in minutes ($\downarrow$). SC: Skill Creator. Best Dice in bold, second best underlined.}
    \label{tab:skill_induction_ablation}
    \begingroup
    \footnotesize
    \setlength{\tabcolsep}{1.6pt}
    \renewcommand{\arraystretch}{1.1}
    \begin{tabular*}{\columnwidth}{@{\extracolsep{\fill}}lccccccccc@{}}
        \toprule
        & \multicolumn{3}{c}{Active contour} & \multicolumn{3}{c}{Polygon} & \multicolumn{3}{c}{Paintbrush} \\
        \cmidrule(lr){2-4}\cmidrule(lr){5-7}\cmidrule(l){8-10}
        Skills & Dice & Tok. & Time & Dice & Tok. & Time & Dice & Tok. & Time \\
        \midrule
        Codex SC         & 0.771 & 4.11 & 7.54  & 0.702 & 65.68 & 37.68 & 0.745 & 49.31 & 30.12 \\
        \ + adaptation   & \underline{0.827} & 2.62 & 5.08  & 0.763 & 54.10 & 27.62 & 0.714 & 20.61 & 16.30 \\
        \midrule
        Our initial      & 0.740 & 2.37 & 4.74  & \underline{0.870} & 48.39 & 38.70 & \underline{0.774} & 4.07 & 8.44 \\
        \ \textbf{+ adaptation} & \textbf{0.912} & 7.19 & 11.14 & \textbf{0.875} & 52.71 & 43.80 & \textbf{0.796} & 8.82 & 12.43 \\
        \bottomrule
    \end{tabular*}
    \endgroup
\end{table}

\Cref{tab:skill_induction_ablation} evaluates the two stages on the meningioma ET target, for three ways of producing the initial mask.
Adaptation acts differently on the two initial libraries.
On ours, it raises the Dice for every initialization at a higher execution cost, most with active contours (0.740 to 0.912).
The adapted active-contour skills are also the fastest to execute (11.14~min, against 43.80~min with the polygon tool).
Our initial skills already need fewer tokens than those of Codex Skill Creator for every initialization, so what one recording adds is knowledge of the new tumor type.
On the skills that Codex Skill Creator builds from the same source recordings, adaptation mainly lowers the cost (49.31\,M to 20.61\,M tokens with the paintbrush), but the Dice changes only by $-0.031$ to $+0.061$ and stays below our adapted library for every initialization.
With the recordings and the adaptation identical, this gap comes from how Stage~I induces the initial library.
Further ablations are reported in the supplementary material.

\subsection{Skill transfer across models}
\label{sec:rq_model_transfer}
\begin{figure}[t]
    \centering
    \includegraphics[width=\columnwidth]{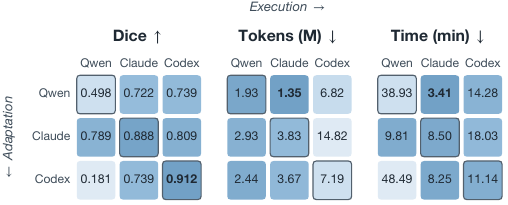}
    \caption{\textbf{Cross-model skill transfer.}
    Meningioma ET.
    Rows give the adaptation model, columns the executor. Outlined
    cells use the same model for both. Darker is better, the best in bold.}
    \label{fig:model_transfer}
\end{figure}

Computational and privacy constraints in clinical deployment motivate an asymmetric setting, in which a frontier model adapts the skills offline and a lightweight local agent executes these routine segmentations.
We therefore cross Qwen, Claude, and Codex as the adaptation model (rows) and the executor (columns) in \cref{fig:model_transfer}.
Claude-adapted skills raise Qwen from 0.498 with its own skills to 0.789, and Qwen-adapted skills reach 0.722 and 0.739 with Claude and Codex.
Between Claude and Codex, skills transfer in both directions with a moderate loss: Claude-adapted skills drop from 0.888 to 0.809 when Codex executes them, and Codex-adapted skills from 0.912 to 0.739 when Claude does.
Overall, five of the six cross-model pairings reach a Dice of at least 0.722. The exception is Codex-adapted skills executed by Qwen, which reach only 0.181 as several runs time out before saving a mask.
These skills leave many image-dependent decisions to the executor, which Stage~II verifies only with the adapting model and which Qwen cannot make reliably.
Transfer thus depends on what the procedures compute: decisions computed deterministically by executable procedures carry over between executors, whereas those deferred to the executor must be made again by each executor from what it sees on screen.

\section{Conclusion}
\label{sec:conclusion}
We presented \emph{MASTER}, an agentic framework that learns medical image segmentation skills from expert recordings and transfers them to unseen targets.
Through execution-verified skill induction on source demonstrations and one-shot adaptation from a single recording with execution feedback, it lets a general-purpose MLLM agent annotate, inspect, and refine 3D segmentations in annotation software without training a segmentation model.
On seven anatomical and pathological targets across MRI and CT, \emph{MASTER} reaches a mean Dice of 0.799, against 0.656 for the best promptable model and 0.513 for the best skill-building baseline, and its skills transfer between frontier MLLMs.
By turning a demonstration into reusable, verified skills, \emph{MASTER} offers a practical way to extend automated segmentation to new targets defined by clinical experts, who only need to demonstrate the annotation once.
Future work includes validation on larger cohorts and more modalities, and cheaper, more stable execution, especially with lightweight local executors.

\section*{Acknowledgments}
This work was supported by NIH grants R00HD103912, R01HD121683, and R01MH133313 (Y.W.), and Neuromorphometrics, Inc.
We thank the organizers and data contributors of the BraTS challenges for making their data publicly available, and the neuroradiologists and annotation coordinators of the ASNR-MICCAI BraTS 2025 Lighthouse Challenge~\cite{amiruddin2025lighthouse,maleki2025bratsmets} for sharing the video-recorded expert annotations used in this work prior to their public release.

\section*{LLM Usage Statement}
The authors take full responsibility for all content of this submission.
LLMs are the object of study: the execution, analysis, and skill-building agents
of the proposed framework and of the skill-building baselines are LLM-based
agents (Claude Code, Codex, and Qwen), as described in
\cref{sec:method,sec:experiments}.
In addition, an LLM-based coding assistant (Claude Code) was used in preparing
this work as follows.
\emph{Writing and editing}: the tool assisted in editing and refining
author-written prose in the paper and supplementary material; the authors
reviewed and revised all changes.
\emph{Related work and citations}: the tool assisted in editing and refining
the author-written related work discussion and citation descriptions; the
authors selected and verified all references.
\emph{Code and implementation}: the tool generated code that the authors
reviewed, edited, or approved.
\emph{Figures, diagrams, and visual material}: the tool assisted in editing
and refining author-produced figures, diagrams, and associated LaTeX, TikZ,
and plotting code.
\emph{Reviewer-style feedback}: neither the full manuscript nor major parts
of it were provided to an LLM provider to obtain reviewer-style feedback.
\emph{Experiments, data, and research ideas}: no LLM or AI tools were used
to design or execute the experiments, analyze the results, create or annotate
the data, or develop the research ideas, hypotheses, claims, or conclusions.
The LLM agents evaluated in this work were solely subjects of the study.

{\small
\bibliographystyle{ieeenat_fullname}
\bibliography{main}
}
\end{document}